\documentclass[letterpaper]{article}
\usepackage[preprint]{aaai2027}
\usepackage[hyphens]{url}
\usepackage{graphicx}
\usepackage{natbib}
\usepackage{caption}
\usepackage{booktabs}

\usepackage{amsmath, amssymb, amsthm}
\usepackage{mathtools}

\newif\iftechreport\techreporttrue

\newtheorem{definition}{Definition}
\newtheorem{proposition}{Proposition}
\newtheorem{theorem}{Theorem}
\newtheorem{lemma}{Lemma}
\newtheorem{corollary}{Corollary}
\newtheorem{example}{Example}

\newtheorem{convention}{Convention}

\newcommand{\attacks}{\rightharpoonup}
\newcommand{\Att}{\mathit{Att}}
\newcommand{\supp}{\mathit{supp}}
\newcommand{\Safe}{\mathit{Safe}}
\newcommand{\inev}{\mathcal{I}}
\newcommand{\outev}{\mathcal{O}}
\newcommand{\CE}{\mathit{CE}}
\newcommand{\PF}{\mathcal{P}}
\newcommand{\Prof}{\Sigma}

\title{Deriving Probabilistic Argumentation: Semantics as Equilibria of One Canonical Game}
\author{Maxime Brouat}
\affiliations{CRIL, CNRS, Univ. Artois, France\\ Department of Informatics, King's College London, UK\\ maxime.brouat@kcl.ac.uk}

\begin{document}
\maketitle
\begingroup\renewcommand\thefootnote{}\footnotetext{Extended version of a paper accepted at AAAI-27. It adds an appendix with the proofs and the computational verification.}\endgroup

\begin{abstract}
Where probabilistic argumentation posits a distribution over
extensions as a primitive, we derive one from a single game, for
stable and grounded semantics on irreflexive frameworks. To every
abstract argumentation framework $AF$ we associate a canonical game
$G_{stab}(AF)$ whose players are the arguments themselves: asserting
is worth $+1$ when no attacker is asserted, $-1$ otherwise,
withdrawing $0$. The stable extensions are exactly the pure Nash
equilibria, and grounded arguments are accepted with probability one
at every equilibrium. Measured against the postulates of Hunter and
Thimm, independent randomisation satisfies foundedness and a tight
multiplicative bound yet violates coherence and optimism; passing to
correlated equilibria, the distributions over stable extensions of
Thimm, Baroni, Giacomin and Vicig reappear as the ex post correlated
equilibria, a face of the correlated-equilibrium polytope, all of
them justifiable. Independence breaks coherence; correlation over
the stable extensions restores it. Every
finite claim is verified in exact rational arithmetic.
\end{abstract}

\section{Introduction}
\label{sec:intro}

Abstract argumentation frameworks, introduced by Dung
\citep{Dung1995}, evaluate arguments solely through the attack
relation between them, by means of extensions: sets of arguments
that can be jointly accepted. The connection to game theory is
present from the very title of Dung's paper, which announces a
``fundamental role in \dots\ $n$-person games''; it has since been
explored mostly in one direction, by encoding games \emph{into}
argumentation frameworks and reading equilibria off their
extensions \citep{Yun2022}, where pure Nash equilibria are
recovered as stable extensions.

This paper takes the converse direction. To every framework $AF$
we associate a game $G_{stab}(AF)$ in which the arguments
themselves are the players: each argument chooses to assert itself
($in$) or to withdraw ($out$); asserting is worth $+1$ when no
attacker is asserted, $-1$ otherwise, and withdrawing is worth
$0$. Two results then connect the classical semantics of $AF$ to
the equilibria of $G_{stab}(AF)$: the stable extensions are
exactly the pure Nash equilibria (Theorem~\ref{thm:stable}), and
every argument of the grounded extension plays $in$ with
probability~$1$ at every Nash equilibrium, pure or mixed
(Theorem~\ref{thm:grounded-in}).

That stable extensions coincide with equilibria is, in essence,
classical: a stable extension is exactly a \emph{kernel} of the
converse attack digraph (an independent, absorbing set), a notion going back
to the solutions of \citet{vonNeumannMorgenstern1944}, whose
existence is already NP-complete \citep{Chvatal1973}. The closest
antecedent we know, the network public-goods game of
\citet{BramoulleKranton2007}, has the maximal independent sets of
an \emph{undirected} graph, the symmetric case of kernels, as its
specialised equilibria. $G_{stab}(AF)$ can be written as a Boolean
game with costs
\citep{HarrensteinEtAl2001,BonzonEtAl2006,WooldridgeEtAl2013}. The
game on the attack graph and its mixed and correlated analysis
have, to our knowledge, no antecedent.

The contribution we press is not this correspondence but what the
\emph{same} game reveals once arguments may randomise: it is the
mixed and, above all, the correlated equilibria of $G_{stab}(AF)$
that make it an instrument for the \emph{epistemic} theory of
argumentation.

Mixed equilibria raise a sharper question. Rather than proposing
them as a new probabilistic semantics, we use them to
\emph{diagnose} how the strategic independence of Nash equilibrium
meets the epistemic postulates of Hunter and Thimm
\citep{HunterThimm2017}. We classify those postulates completely
(Theorem~\ref{thm:classification}): foundedness, a strengthened
rationality condition, and a tight \emph{multiplicative} coherence
bound $p_A\,p_B \leq \tfrac{1}{2}$ hold at every equilibrium,
whereas additive coherence, optimism and justifiability fail. The
mechanism is exact: Nash equilibrium forces the arguments to
randomise \emph{independently}, and it is independence that admits
the incoherent profiles.

This diagnosis carries its own remedy. Dropping independence yields
the \emph{correlated equilibria} of $G_{stab}(AF)$
\citep{Aumann1974,Aumann1987}: distributions over joint acceptance
profiles, which are exactly the probability functions
$P : 2^{Arg} \to [0,1]$ of the epistemic approach. We describe
their polytope by two linear constraints per argument
(Proposition~\ref{prop:ce-char}) and show that the distributions
supported on stable extensions form a \emph{face} of it, with the
pure Nash equilibria as its extreme points
(Proposition~\ref{prop:stable-ce},
Corollary~\ref{cor:ce-structure}); every such distribution is
justifiable (Proposition~\ref{prop:jus}). Two laws govern the whole
polytope: every correlated equilibrium pins the grounded labelling
(Theorem~\ref{thm:grounded-ce}) and obeys the tight conditional
bound $\mu(\inev_A \mid \inev_B) \leq \tfrac{1}{2}$ along every
attack (Theorem~\ref{thm:attack-law}), while additive coherence
already fails inside the polytope. In one sentence:
\emph{independence breaks coherence; correlation over the stable
extensions restores it}.

This last result sits directly against the \emph{probabilities on
extensions} of \citet{ThimmBaroniGiacominVicig2017}, the strand
closest to ours: where they posit a distribution over extensions as
a primitive, as do \citet{KaferEtAl2022} under the name of
element-wise stable semantics, we obtain $\Delta(\mathcal{S}(AF))$ as an equilibrium
notion, the \emph{ex post} correlated equilibria of the game
(Proposition~\ref{prop:stable-ce}). Our contribution is thus one of
unification and derivation rather than of a new semantics: a single
game aligns Dung's stable and grounded semantics, the
Hunter--Thimm postulates, and the distribution-over-extensions
object.

These connections set the construction apart from neighbouring uses
of game theory and probability in argumentation. Probabilistic
argumentation itself divides into the \emph{constellations} approach
\citep{LiOrenNorman2011}, which places a distribution over
sub-frameworks, and the \emph{epistemic} approach engaged above
\citep{Thimm2012,Hunter2013,HunterThimm2017}.

Game-theoretic readings have largely been dialectical and two-player
\citep{ProcacciaRosenschein2005,GrossiVanDerHoek2013}: proof games for
acceptance \citep{ModgilCaminada2009} and zero-sum strength games
\citep{MattToni2008} oppose a proponent to an opponent to settle a
single argument's status, whereas $G_{stab}(AF)$ is an $n$-player
simultaneous-move game, without turns or roles, whose equilibria
describe whole acceptance profiles.

Cooperative tools have served to \emph{rank} arguments rather than
to define extensions, through power indices
\citep{BistarelliTaticchi2019} or the Shapley value of an attack
\citep{AmgoudBenNaimVesic2017}, and ranking and gradual
semantics more broadly
\citep{BonzonDelobelleKoniecznyMaudet2016,YunVesicCroitoru2020,BaroniRagoToni2019,AmgoudDoderVesic2022};
ours is non-cooperative and
definitional, the semantics \emph{being} the equilibria. The converse
encoding, from games into frameworks, runs the other way
\citep{Yun2022,RahwanLarson2008}.

All claims of finite scope are verified by exhaustive
enumeration in exact rational arithmetic; the proofs and full
verification appear in the appendix.

\section{Preliminaries}
\label{sec:prelim}

\subsection{Abstract Argumentation Frameworks}

We recall the framework of \citet{Dung1995}.

\begin{definition}[Abstract Argumentation Framework]
\label{def:af}
An \emph{abstract argumentation framework} (AF) is a pair
$AF = (Arg, \attacks)$ where $Arg$ is a finite non-empty set of
\emph{arguments} and ${\attacks} \subseteq Arg \times Arg$ is an
\emph{attack relation}.

We write $A \attacks B$ to mean that argument $A$ \emph{attacks}
argument $B$. The set of \emph{attackers} of $A$ is
$\Att(A) = \{B \in Arg \mid B \attacks A\}$.
\end{definition}

\begin{definition}[Classical Semantics]
\label{def:semantics}
Let $AF = (Arg, \attacks)$ be an AF and $E \subseteq Arg$.

$E$ is \emph{conflict-free} if for no $A, B \in E$ do we have
$A \attacks B$.

$E$ \emph{defends} $A$ if for every $B \in \Att(A)$, there exists
$C \in E$ with $C \attacks B$.

$E$ is \emph{admissible} if it is conflict-free and defends all of
its elements.

$E$ is a \emph{stable extension} of $AF$ if:
\begin{enumerate}
  \item $E$ is conflict-free, and
  \item for every $A \in Arg \setminus E$, there exists $B \in E$
        with $B \attacks A$.
\end{enumerate}
We denote by $\mathcal{S}(AF)$ the set of all stable extensions of
$AF$.

The \emph{grounded extension} $S_\infty$ of $AF$ is the unique
least fixed point of the \emph{characteristic function}
$\mathcal{F}_{AF} : 2^{Arg} \to 2^{Arg}$ defined by
$\mathcal{F}_{AF}(S) = \{A \in Arg \mid S \text{ defends } A\}$.
It is computed iteratively as $S_0 = \emptyset$ and
$S_{k+1} = \mathcal{F}_{AF}(S_k)$, with
$S_\infty = \bigcup_{k \geq 0} S_k$.
\end{definition}

These semantics, and the principles by which extension-based
semantics are compared, are treated comprehensively by
\citet{BaroniCaminadaGiacomin2011} and \citet{BaroniGiacomin2007}.

\subsection{Probabilistic Argumentation: the Epistemic Approach}
\label{subsec:epistemic}

The epistemic approach to probabilistic argumentation
\citep{Hunter2012,Thimm2012,Hunter2013,HunterThimm2017} interprets a
probability assignment to arguments as the degree of belief that
each argument is acceptable, and constrains it by postulates
reflecting the structure of the framework rather than by a fixed
semantics.

\begin{definition}[Probability function]
\label{def:probfun}
A \emph{probability function} on $Arg$ is a map
$P : 2^{Arg} \to [0,1]$ with $\sum_{E \subseteq Arg} P(E) = 1$.
For $A \in Arg$ one abbreviates
$P(A) = \sum_{E \ni A} P(E)$, the \emph{marginal} probability of
$A$.
\end{definition}

Following \citet{HunterThimm2017} (the postulate COH originates in
\citet{Hunter2013}, JUS in \citet{Thimm2012}), a probability
function $P$ is:
\begin{itemize}
  \item \textbf{COH} (\emph{coherent}) if $A \attacks B$ implies
        $P(A) \leq 1 - P(B)$;
  \item \textbf{SFOU} (\emph{semi-founded}) if $P(A) \geq 0.5$
        for every $A$ with $\Att(A) = \emptyset$;
  \item \textbf{FOU} (\emph{founded}) if $P(A) = 1$ for every $A$
        with $\Att(A) = \emptyset$;
  \item \textbf{SOPT} (\emph{semi-optimistic}) if
        $P(A) \geq 1 - \sum_{B \in \Att(A)} P(B)$ for every $A$
        with $\Att(A) \neq \emptyset$;
  \item \textbf{OPT} (\emph{optimistic}) if
        $P(A) \geq 1 - \sum_{B \in \Att(A)} P(B)$ for every
        $A \in Arg$;
  \item \textbf{JUS} (\emph{justifiable}) if $P$ is coherent and
        optimistic;
  \item \textbf{RAT} (\emph{rational}) if $A \attacks B$ and
        $P(A) > 0.5$ imply $P(B) \leq 0.5$.
\end{itemize}
We write $\PF_t(AF)$ for the set of probability functions
satisfying postulate $t$. These classes form a hierarchy
$\PF_{\mathrm{JUS}}(AF) \subseteq
\PF_{\mathrm{COH}}(AF) \subseteq \PF_{\mathrm{RAT}}(AF)$, with
inclusions that are strict in general \citep{HunterThimm2017}. Note that all the postulates above
constrain only the marginals $(P(A))_{A \in Arg}$, not the joint
distribution $P$.

\subsection{Game Theory: Nash and Correlated Equilibria}
\label{subsec:gametheory}

We briefly recall the standard solution concepts. A \emph{finite
game in normal form} is a tuple $G = (N,\, (S_i)_{i \in N},\,
(u_i)_{i \in N})$ with a finite set $N$ of \emph{players}, a finite
set $S_i$ of \emph{pure strategies} for each player, and utilities
$u_i : \prod_{j \in N} S_j \to \mathbb{R}$. Writing $\Delta(X)$ for
the set of probability distributions over a finite set $X$, a
\emph{mixed strategy} for player $i$ is some $\sigma_i \in
\Delta(S_i)$, with \emph{support} $\supp(\sigma_i) = \{s_i \mid
\sigma_i(s_i) > 0\}$; a mixed profile $\sigma = (\sigma_j)_{j \in
N}$ gives player $i$ the expected utility
$U_i(\sigma) = \sum_{s} \bigl(\prod_{j \in N} \sigma_j(s_j)\bigr)\,
u_i(s)$. The profile is a \emph{Nash equilibrium} (NE) if no
unilateral deviation is profitable, i.e.\
$U_i(\sigma_i, \sigma_{-i}) \geq U_i(\sigma'_i, \sigma_{-i})$ for
every $i$ and every $\sigma'_i \in \Delta(S_i)$, where
$\sigma_{-i} = (\sigma_j)_{j \neq i}$ denotes the strategies of the
other players; equivalently, each player is indifferent among all
the pure strategies in $\supp(\sigma_i)$, every one of which is a
best response to $\sigma_{-i}$. A NE is \emph{pure} if each
$\sigma_i$ is a Dirac measure. Every finite game admits a Nash
equilibrium in mixed strategies \citep{Nash1950}, though not
necessarily a pure one.

Nash equilibrium requires the players to randomise independently.
Aumann's notion of correlated equilibrium
\citep{Aumann1974,Aumann1987} drops this requirement:
the joint behaviour of the players is described by a single
distribution over pure strategy profiles, which need not be a
product.

\begin{definition}[Correlated Equilibrium]
\label{def:ce}
Let $G = (N, (S_i)_{i \in N}, (u_i)_{i \in N})$ be a finite game
in normal form. A distribution $\mu \in
\Delta\bigl(\prod_{i \in N} S_i\bigr)$ is a \emph{correlated
equilibrium} (CE) of $G$ if for every player $i \in N$ and all
$x, y \in S_i$:
\begin{equation}
\label{eq:ce-def}
  \sum_{s_{-i} \in S_{-i}} \mu(x, s_{-i})\,
  \bigl[\, u_i(x, s_{-i}) - u_i(y, s_{-i}) \,\bigr] \;\geq\; 0,
\end{equation}
where $S_{-i} = \prod_{j \neq i} S_j$.
We denote by $\CE(G)$ the set of correlated equilibria of $G$.
\end{definition}

The standard interpretation is mediated play: a mediator draws
$s \sim \mu$ and privately recommends $s_i$ to each player $i$;
condition \eqref{eq:ce-def} states that obeying the recommendation
is a best response given the posterior belief it induces. Since
the conditions \eqref{eq:ce-def} are linear in $\mu$, the set
$\CE(G)$ is a polytope. Nash equilibria correspond exactly to the
correlated equilibria that are product measures
\citep{Aumann1987}; we make this precise for our game in
Lemma~\ref{lem:product}.

\section{The Argumentation Game $G_{stab}(AF)$}
\label{sec:game}

\begin{convention}
\label{conv:irreflexive}
Throughout the rest of the paper, attack relations are
\emph{irreflexive}: $A \not\attacks A$ for all $A \in Arg$.
\end{convention}

This restriction is necessary: a self-attacker can never
profitably assert itself, so $out$ is always a best response for
it, whereas stability demands that it be attacked \emph{by the
extension}. On a self-attacking framework the two requirements
diverge, and the correspondence between stable extensions and
Nash equilibria breaks. The natural repairs inherit the failure:
forcing self-attackers to play $out$, or making their assertion
cost $-1$ unconditionally, leaves withdrawal dominant, so on
$(\{A\}, \{A \attacks A\})$, the smallest such framework, the
empty profile is an equilibrium while $\mathcal{S}(AF) = \emptyset$.

\begin{definition}[Argumentation Game]
\label{def:gstab}
Let $AF = (Arg, \attacks)$ be a finite AF.
The \emph{argumentation game} $G_{stab}(AF)$ is defined as follows:
\begin{itemize}
  \item \textbf{Players:} $N = Arg$ (each argument is a player).
  \item \textbf{Pure strategies:} $S_A = \{in, out\}$ for each
        $A \in Arg$.
  \item \textbf{Utility function:} for argument $A$ under pure
        profile $s : Arg \to \{in, out\}$, the utility $u_A(s)$ is
        given by~\eqref{eq:udef}.
\end{itemize}
\begin{equation}
\label{eq:udef}
u_A(s) = \begin{cases}
  +1 & \text{if } s(A)\!=\!in,\ \forall B\!\in\!\Att(A)\!:\, s(B)\!=\!out,\\
  -1 & \text{if } s(A)\!=\!in,\ \exists B\!\in\!\Att(A)\!:\, s(B)\!=\!in,\\
  \phantom{+}0  & \text{if } s(A)\!=\!out.
\end{cases}
\end{equation}
A \emph{mixed strategy} for argument $A$ is a probability
$p_A \in [0,1]$ of playing $in$ (and $1-p_A$ of playing $out$).
Under independent mixed strategies $p = (p_A)_{A \in Arg}$, write
\[
  \pi_A \;=\; \prod_{B \in \Att(A)}(1-p_B)
\]
for the probability that all attackers of $A$ play $out$; by
irreflexivity (Convention~\ref{conv:irreflexive}) this product
ranges over the \emph{other} players' strategies only. The
expected utility of $A$ playing $in$ is then
\begin{equation}
  U_A(in,\; p_{-A}) = \pi_A - (1 - \pi_A) = 2\pi_A - 1,
  \label{eq:uin}
\end{equation}
and $U_A(out,\; p_{-A}) = 0$.

A mixed profile $p^* = (p^*_A)_{A \in Arg} \in [0,1]^{Arg}$ is a
\textbf{Nash equilibrium} of $G_{stab}(AF)$ if for every
$A \in Arg$,
\begin{align}
  p^*_A \in (0,1) &\;\Rightarrow\; U_A(in, p^*_{-A}) = 0,
    \label{eq:mixed} \\
  p^*_A = 1 &\;\Rightarrow\; U_A(in, p^*_{-A}) \geq 0,
    \label{eq:in} \\
  p^*_A = 0 &\;\Rightarrow\; U_A(in, p^*_{-A}) \leq 0.
    \label{eq:out}
\end{align}
The first line is the indifference condition for a randomising
argument; the other two state that asserting ($in$) or
withdrawing ($out$) is, respectively, a best response when played
purely. This is the standard best-response characterisation of
Nash equilibria for players with two pure strategies.
\end{definition}

The payoffs are canonical only up to sign: any $+a$, $-b$ with
$a, b > 0$ yields the same pure equilibria, so $G_{stab}(AF)$ fixes an \emph{ordinal} preference
(acceptance is good, acceptance under attack is bad, withdrawal
neutral), not a numerical one. What the construction posits is thus
this minimal ordinal game; the distribution-over-extensions object
of the later sections is \emph{derived} from its equilibria, not
built into its payoffs. The numerical bounds do depend on the
normalisation $a = b$, as the paragraph on general payoffs makes
explicit.

\paragraph{Profiles, events and induced probability functions.}
It will be convenient to phrase utilities in terms of events. We
write $\Prof = \{in, out\}^{Arg}$ for the set of pure strategy
profiles. A profile $s \in \Prof$ is identified with the set
$E_s = \{A \in Arg \mid s(A) = in\}$; conversely, for
$E \subseteq Arg$ we write $s_E$ for the corresponding profile, so
that $\Prof \cong 2^{Arg}$. Under this identification, a
distribution $\mu \in \Delta(\Prof)$ \emph{is} a probability
function on $Arg$ in the sense of Definition~\ref{def:probfun},
with marginals $P_\mu(A) = \mu(\inev_A)$ where, for $A \in Arg$,
we define the events
\begin{align*}
  \inev_A &= \{s \in \Prof \mid s(A) = in\}, \\
  \outev_A &= \{s \in \Prof \mid s(A) = out\}, \\
  \Safe_A &= \{s \in \Prof \mid s(B) = out \text{ for all } B \in \Att(A)\}.
\end{align*}
The event $\Safe_A$ states that all attackers of $A$ are
withdrawn; by Convention~\ref{conv:irreflexive}, $A \notin
\Att(A)$, so membership of $s$ in $\Safe_A$ does not depend on the
coordinate $s(A)$. The utility of Definition~\ref{def:gstab} then
reads, for any $s \in \Prof$,
\begin{equation}
\label{eq:u-events}
  u_A(s) =
  \begin{cases}
    +1 & \text{if } s \in \inev_A \cap \Safe_A,\\
    -1 & \text{if } s \in \inev_A \setminus \Safe_A,\\
    \phantom{+}0 & \text{if } s \in \outev_A,
  \end{cases}
\end{equation}
and, writing $u_A(in, s_{-A})$ for the deviation of $A$ to $in$,
\begin{equation}
\label{eq:u-events-dev}
  u_A(in, s_{-A}) =
  \begin{cases}
    +1 & \text{if } s \in \Safe_A,\\
    -1 & \text{otherwise,}
  \end{cases}
\end{equation}
where the second identity uses irreflexivity: replacing $s(A)$ by
$in$ does not affect membership in $\Safe_A$. Finally, every mixed
profile $p \in [0,1]^{Arg}$ induces the \emph{product} distribution
$\mu_p \in \Delta(\Prof)$ given by
$\mu_p(s) = \prod_{A \in E_s} p_A \prod_{A \notin E_s} (1 - p_A)$,
whose marginals are $P_{\mu_p}(A) = p_A$.
We say that a mixed profile $p$ \emph{satisfies a postulate} if
the induced product $\mu_p$ does; since all the postulates
recalled above constrain only the marginals, this is a property of
the vector $p$ itself.

The identification equates two readings of one number:
strategically, $p_A$ is the propensity of argument $A$ to assert
itself; epistemically, it is the degree of belief of an external
observer that $A$ is acceptable. The
payoffs encode the normative standard beneath both readings, that
asserting under an accepted attacker is untenable. In the
correlated sections, the mediator may be read as any judge,
dialogue protocol or aggregation procedure that draws a joint
labelling and recommends it; the stable face is then the lottery
over stable labellings, whose draw may, ex post, be disclosed.
Before the draw, the observer's degree of belief in $A$ is
$P_\mu(A)$.

\section{Stable and Grounded Semantics as Equilibria}
\label{sec:main}

\subsection{Stable Extensions as Pure Nash Equilibria}

\begin{theorem}[Stable Extensions and Pure Nash Equilibria]
\label{thm:stable}
Let $AF = (Arg, \attacks)$ be a finite AF. A set $E \subseteq Arg$
is a stable extension of $AF$ if and only if the pure strategy
profile $s^*_E : Arg \to \{in, out\}$ defined by
\[
  s^*_E(A) = \begin{cases} in & \text{if } A \in E \\ out & \text{if } A \notin E \end{cases}
\]
is a pure Nash equilibrium of $G_{stab}(AF)$.
\end{theorem}

\begin{corollary}
$G_{stab}(AF)$ has no pure Nash equilibrium if and only if $AF$ has
no stable extension.
\end{corollary}

\begin{example}
\label{ex:stable-all}
We illustrate Theorem~\ref{thm:stable} on several AFs:
\begin{center}
\small
\setlength{\tabcolsep}{4pt}
\begin{tabular}{@{}lll@{}}
\toprule
Attacks & Stable ext. & Pure Nash eq. \\
\midrule
$A \attacks B$ & $\{A\}$ & $(1,0)$ \\
$A \attacks B,\, B \attacks A$ & $\{A\}, \{B\}$ & $(1,0),\ (0,1)$ \\
$A \attacks B \attacks C \attacks A$ & none & none \\
$A \attacks B,\, C \attacks B$ & $\{A,C\}$ & $(1,0,1)$ \\
\bottomrule
\end{tabular}
\end{center}
\end{example}

\subsection{The Grounded Extension at Every Equilibrium}

\begin{lemma}[Structural Lemma]
\label{lem:structure}
Let $p^*$ be any Nash equilibrium of $G_{stab}(AF)$. For every
argument $A \in Arg$:
\begin{enumerate}
  \item[(a)] If $\Att(A) = \emptyset$, then $p^*_A = 1$.
  \item[(b)] If $p^*_A > 0$, then
             $\displaystyle\prod_{B \in \Att(A)}(1-p^*_B) \geq \tfrac{1}{2}$.
  \item[(c)] If $A \attacks C$ and $p^*_A > \tfrac{1}{2}$, then $p^*_C = 0$.
\end{enumerate}
\end{lemma}

\begin{theorem}[Grounded Arguments Play $in$ at Every Nash]
\label{thm:grounded-in}
Let $AF = (Arg, \attacks)$ be a finite AF and $p^*$ any Nash
equilibrium of $G_{stab}(AF)$. For every $A \in S_\infty$:
\[
  p^*_A = 1
\]
\end{theorem}

\begin{corollary}[Grounded Extension as Lower Bound on Nash Supports]
\label{cor:grounded}
For every Nash equilibrium $p^*$ of $G_{stab}(AF)$:
\[
  S_\infty \;\subseteq\; \{A \in Arg \mid p^*_A = 1\}
\]
In particular, for every \emph{pure} Nash equilibrium with support
$E = \{A \mid p^*_A = 1\}$: $S_\infty \subseteq E$.
\end{corollary}

This is the more surprising half of the correspondence:
Theorem~\ref{thm:stable} matches stable extensions to
\emph{particular} equilibria, whereas the grounded arguments are
forced in at \emph{every} equilibrium, pure or mixed, so no
rational play, however hedged, can reject a grounded argument.
Theorem~\ref{thm:grounded-ce} will drop even independence: the
grounded arguments remain pinned at every \emph{correlated}
equilibrium.

\emph{Sharpness.} Over the \emph{pure} equilibria, the inclusion
$S_\infty \subseteq \bigcap_{p^*} \supp(p^*)$ is in general
strict, for two reasons. First, a grounded-$undec$ argument that
belongs to every stable extension appears in every pure Nash
support yet lies outside $S_\infty$:
$AF = (\{A,B,C\},\; \{A \attacks B,\; B \attacks A,\;
A \attacks C,\; C \attacks B\})$ has $S_\infty = \emptyset$ and
unique stable extension $\{A\}$. Second, when
$\mathcal{S}(AF) = \emptyset$ there are no pure equilibria and the
intersection of the empty family is conventionally
$Arg \supseteq S_\infty$, as on the $3$-cycle with an isolated
argument, where $S_\infty$ contains only the isolated argument. The
inclusion itself holds without exception
(Corollary~\ref{cor:grounded}). This intersection equals
$\bigcap_{E \in \mathcal{S}(AF)} E$ (Theorem~\ref{thm:stable}), and
coincides with $S_\infty$ exactly when every $undec$ argument is
excluded from some stable extension; the mixed case is left open.

\section{Mixed Equilibria and the Epistemic Postulates}
\label{sec:mixed}

The mixed Nash equilibria of $G_{stab}(AF)$ are the natural
\emph{baseline}: they ask what the game prescribes when the
arguments randomise \emph{independently}, each equilibrium $p^*$
inducing the product probability function $\mu_{p^*}$ with marginals
$P(A) = p^*_A$. This baseline is
not the semantics we advocate but the control for the next
section; we measure it against the epistemic postulates recalled
in the preliminaries. One
structural tension shows at once: the condition for an argument to
randomise is \emph{multiplicative} with a threshold
($p^*_A \in (0,1)$ forces
$\prod_{B \in \Att(A)}(1 - p^*_B) = \tfrac{1}{2}$), whereas
coherence and optimism are \emph{additive} constraints on the
marginals, so there is no reason to expect the former to imply the
latter. The theorem below settles the baseline completely. Its failures
are the price of independent play; the next section recovers
coherence by correlating \emph{over the stable extensions}, the
specific correlated object that repairs it.

\begin{theorem}[Classification of the postulates at Nash equilibria]
\label{thm:classification}
Let $AF = (Arg, \attacks)$ be an AF and $p^*$ any Nash equilibrium
of $G_{stab}(AF)$. Then:
\begin{enumerate}
  \item[(i)] $p^*$ satisfies FOU, hence SFOU;
  \item[(ii)] $p^*$ satisfies RAT, in the following strengthened
        form: for every attack $A \attacks B$, if
        $p^*_A > \tfrac{1}{2}$ then $p^*_B = 0$;
  \item[(iii)] $p^*$ satisfies the \emph{multiplicative coherence}
        bound: for every attack $A \attacks B$,
        \[
          p^*_A \cdot p^*_B \;\leq\; \tfrac{1}{2},
        \]
        and the bound is attained (Example~\ref{ex:coh-fail});
  \item[(iv)] $p^*$ need \emph{not} satisfy COH
        (Example~\ref{ex:coh-fail}), nor SOPT, OPT or JUS
        (Example~\ref{ex:opt-fail}), even when the equilibrium
        is quasi-strict (defined below).
\end{enumerate}
\end{theorem}

\begin{example}[Failure of COH]
\label{ex:coh-fail}
Let $AF = (\{A, B, C\}, \{A \attacks B,\; B \attacks A,\;
A \attacks C\})$ and
$p^* = (\tfrac{1}{2}, \tfrac{1}{2}, t)$ for any $t \in [0,1]$:
$A$ and $B$ each face a sole attacker at $\tfrac{1}{2}$ and are
indifferent, and so is $C$, since
$U_C(in, p^*_{-C}) = 2(1 - p^*_A) - 1 = 0$; every such profile is
a Nash equilibrium. At $t = 1$, however, $A \attacks C$ with
$p^*_A + p^*_C = \tfrac{3}{2} > 1$: COH fails. The mechanism is
the knife-edge indifference of $C$: when the sole attacker of an
argument is played with probability exactly $\tfrac{1}{2}$,
expected-utility rationality places \emph{no upper bound} on the
acceptance probability of the attacked argument. The same profile
attains the bound of Theorem~\ref{thm:classification}(iii),
$p^*_A \, p^*_C = \tfrac{1}{2}$, strictly weaker than additive
coherence, which would force $p^*_A + p^*_C \leq 1$ and hence
$p^*_A p^*_C \leq \tfrac{1}{4}$: the gap from $\tfrac{1}{4}$ to
$\tfrac{1}{2}$ is exactly what independent randomisation concedes.
For comparison, $\mathcal{S}(AF) = \{\{A\}, \{B, C\}\}$, whose
distributions have marginals on the segment
$\lambda(1,0,0) + (1-\lambda)(0,1,1)$, where coherence holds with
equality; we return to this contrast once correlation enters.
\end{example}

\emph{Sampling.} The equilibria of Example~\ref{ex:coh-fail} lie
on the indifference variety $\prod_{B \in \Att(A)}(1 - p_B) =
\tfrac{1}{2}$, which has measure zero in $[0,1]^{Arg}$. Random
sampling of mixed profiles therefore never encounters a mixed
equilibrium: in effect it tests the postulates only on pure
equilibria, where COH holds trivially by conflict-freeness. This
explains why a sampling-based numerical exploration can suggest
that coherence holds in general. The verification reported in the
appendix works instead with exact arithmetic on
explicitly constructed equilibria and exhaustively enumerated
finite objects.

\emph{Refinements do not help.} Call an equilibrium
\emph{quasi-strict} if every pure best response of every player
lies in the support of its strategy. Even these can violate
coherence: for
$AF = (\{Z, W, A, B\}, \{Z \attacks W,\; W \attacks Z,\;
Z \attacks A,\; A \attacks B\})$ the profile
$p^* = (\tfrac{1}{2}, \tfrac{1}{2}, \tfrac{2}{5}, 1)$ is
quasi-strict ($B$ plays $in$ strictly, the others being
indifferent) yet has $p^*_A + p^*_B = \tfrac{7}{5} > 1$;
trembling-hand perfection and properness likewise mix
independently, so only correlation, which lets choices be
dependent, can restore coherence.

\begin{example}[Failure of SOPT, OPT and JUS]
\label{ex:opt-fail}
Let $Arg = \{X, Y, A_1, A_2, C\}$ with $X \attacks Y$,
$Y \attacks X$, $X \attacks A_1$, $X \attacks A_2$,
$A_1 \attacks C$, $A_2 \attacks C$, and
$p^* = (\tfrac{1}{2}, \tfrac{1}{2}, \tfrac{3}{10}, \tfrac{3}{10}, 0)$.
The first four arguments each face a sole attacker at
$\tfrac{1}{2}$ and are exactly indifferent, while
$U_C(in, p^*_{-C}) = 2(\tfrac{7}{10})^2 - 1 = -\tfrac{1}{50} < 0$
forces $p^*_C = 0$ by \eqref{eq:mixed} and \eqref{eq:in}. But SOPT requires
$P(C) \geq 1 - p^*_{A_1} - p^*_{A_2} = \tfrac{2}{5}$, so SOPT, OPT
and JUS all fail: an argument facing two mildly believed attackers
is too risky to assert, the product $(\tfrac{7}{10})^2$ lying below
the threshold $\tfrac{1}{2}$, where the additive postulates would
still grant it belief.
\end{example}

The failures share one mechanism: Nash equilibrium forces the
arguments to randomise \emph{independently}, and independence is
exactly what the knife-edge profiles above exploit. The next
section lifts that requirement; the coherent object it recovers is
the correlation over the stable extensions, namely
$\Delta(\mathcal{S}(AF))$.

\section{Correlated Equilibria and Epistemic Semantics}
\label{sec:correlated}

We now study the correlated equilibria
(Definition~\ref{def:ce}) of $G_{stab}(AF)$. The objects involved
are distributions $\mu \in \Delta(\Prof)$ over \emph{joint}
acceptance profiles, no longer required to factorise, that is, by
the identification above,
exactly the probability functions of Definition~\ref{def:probfun}. We first establish two laws that
bind the whole polytope, grounded pinning
(Theorem~\ref{thm:grounded-ce}) and a conditional attack law
(Theorem~\ref{thm:attack-law}); we then prove that the
distributions supported on stable extensions form a face of the
polytope (Proposition~\ref{prop:stable-ce},
Corollary~\ref{cor:ce-structure}), every such distribution being a
justifiable probability function (Proposition~\ref{prop:jus}), in
contrast with Example~\ref{ex:coh-fail}.

For $\mu \in \Delta(\Prof)$ and events
$X, Y \subseteq \Prof$ we write $\mu(X) = \sum_{s \in X} \mu(s)$
and, when $\mu(Y) > 0$, $\mu(X \mid Y) = \mu(X \cap Y)/\mu(Y)$,
with the events $\inev_A$, $\outev_A$, $\Safe_A$ defined above.

\subsection{The Correlated Equilibrium Polytope of $G_{stab}$}

\begin{proposition}[Characterisation of $\CE(G_{stab})$]
\label{prop:ce-char}
Let $AF = (Arg, \attacks)$ be an AF and $\mu \in \Delta(\Prof)$.
Then $\mu \in \CE(G_{stab}(AF))$ if and only if for every
$A \in Arg$:
\begin{align}
  2\,\mu(\inev_A \cap \Safe_A) \;&\geq\; \mu(\inev_A),
  \tag{$C_1^A$}\label{eq:c1}\\
  2\,\mu(\outev_A \cap \Safe_A) \;&\leq\; \mu(\outev_A).
  \tag{$C_2^A$}\label{eq:c2}
\end{align}
\end{proposition}

Proposition~\ref{prop:ce-char} describes $\CE(G_{stab}(AF))$ as
the intersection of the simplex $\Delta(\Prof)$ with $2|Arg|$
half-spaces: a polytope in dimension $2^{|Arg|} - 1$, over which
linear objectives (e.g.\ maximising or minimising the acceptance
probability $\mu(\inev_A)$ of a given argument) can be optimised
by linear programming. The reading of
\eqref{eq:c1}--\eqref{eq:c2} is direct: an argument that the
mediator recommends to assert must be safe with probability at
least $\tfrac{1}{2}$, and an argument it recommends to withdraw
must be safe with probability at most $\tfrac{1}{2}$.

That polytope is linear; the game's multiplicative structure lives
one level down, on its product-measure slice, where the acceptance
marginals of a Nash profile obey the safety events
$\prod_{B}(1 - p_B)$ (Lemma~\ref{lem:product}). These marginals, in
the vertex-weight space $[0,1]^{Arg}$, are the multiplicative
counterpart of the additive \emph{fractional kernels} of
\citet{AharoniHolzman1998} (which impose $x_A + x_B \leq 1$ along
attacks): the two coincide on integral kernels, the stable
extensions, and diverge on the fractional interior, the
additive-versus-multiplicative gap at this paper's core.

The next lemma confirms that
Proposition~\ref{prop:ce-char} is a strict generalisation of the
Nash analysis of Definition~\ref{def:gstab}: on product measures,
conditions \eqref{eq:c1}--\eqref{eq:c2} factorise into the Nash
conditions \eqref{eq:mixed}--\eqref{eq:out}. This instantiates,
for $G_{stab}$, the classical fact that Nash equilibria are
exactly the correlated equilibria that are product measures
\citep{Aumann1987}.

\begin{lemma}[Nash equilibria as product correlated equilibria]
\label{lem:product}
For $p = (p_A)_{A \in Arg} \in [0,1]^{Arg}$, let
$\mu_p \in \Delta(\Prof)$ be the induced product measure.
Then $\mu_p \in \CE(G_{stab}(AF))$ if and only if $p$ is a Nash
equilibrium of $G_{stab}(AF)$.
\end{lemma}

\emph{General payoffs.} Let $G^{a,b}_{stab}(AF)$ be the variant of
$G_{stab}(AF)$ with payoffs $+a$ for a safely accepted argument and
$-b$ for an accepted but attacked one ($a, b > 0$). The computation
in the proof of Proposition~\ref{prop:ce-char} yields the
thresholds $\mu(\Safe_A \mid \inev_A) \geq \frac{b}{a+b}$ and
$\mu(\Safe_A \mid \outev_A) \leq \frac{b}{a+b}$. All results of the next subsection are
insensitive to this generalisation: conditions (1) and (2) of
Proposition~\ref{prop:stable-ce} do not involve the payoffs, pure
Nash equilibria depend only on their \emph{signs}, and the
implication (2)~$\Rightarrow$~CE uses only the extreme conditional
probabilities $1$ and $0$, which satisfy any threshold.
So are Theorems~\ref{thm:grounded-in} and~\ref{thm:grounded-ce},
foundedness, and the failures of COH, SOPT, OPT and JUS. The bounds
change in value. Theorem~\ref{thm:classification}(iii) becomes
$p^*_A p^*_B \leq \frac{a}{a+b}$ and Theorem~\ref{thm:attack-law}
becomes $\mu(\inev_A \cap \inev_B) \leq \frac{a}{a+b}\,\mu(\inev_B)$.
One postulate changes in truth. RAT holds at every Nash
equilibrium of every framework if and only if $b \geq a$ (see the appendix). The
normalisation $a = b$ is the only one whose threshold is
$\tfrac{1}{2}$, the neutral point of the postulates, and it carries
the least penalty under which RAT holds.

Two laws bind the polytope as a whole. The first extends
Theorem~\ref{thm:grounded-in} from Nash to all correlated
equilibria.

\begin{theorem}[Grounded pinning]
\label{thm:grounded-ce}
Let $\mu \in \CE(G_{stab}(AF))$. Then $\mu(\inev_A) = 1$ for every
$A \in S_\infty$, and $\mu(\inev_A) = 0$ for every argument
attacked by $S_\infty$.
\end{theorem}

\begin{corollary}[Restriction to the undecided part]
\label{cor:ce-restriction}
Let $U$ be the set of arguments neither in $S_\infty$ nor attacked
by it, and $AF{\downarrow}U$ the restriction of $AF$ to $U$. Every
$\mu \in \CE(G_{stab}(AF))$ is carried by the profiles asserting
$S_\infty$ and withdrawing the arguments it attacks, and projection
onto the $U$-coordinates is an affine isomorphism
$\CE(G_{stab}(AF)) \cong \CE(G_{stab}(AF{\downarrow}U))$. The
polytope thus lives in dimension $2^{|U|} - 1$ rather than
$2^{|Arg|} - 1$, and when $U = \emptyset$, as on acyclic
frameworks, it is the singleton consisting of the Dirac measure on
$s_{S_\infty}$: the mediator has no freedom at all.
\end{corollary}

All correlation is thus confined to the cyclic, undecided part of
the framework. The second law is the trace that the incentive
constraints leave on every attack.

\begin{theorem}[Conditional attack law]
\label{thm:attack-law}
Let $\mu \in \CE(G_{stab}(AF))$ and $A \attacks B$. Then
\[
  \mu(\inev_A \cap \inev_B) \;\leq\; \tfrac{1}{2}\,\mu(\inev_B):
\]
conditionally on the attacked argument being asserted, its
attacker is asserted with probability at most $\tfrac{1}{2}$.
Consequently $\mu(\inev_A) + \mu(\inev_B) \leq \tfrac{3}{2}$ along
every attack, and $\mu(\inev_A) + \mu(\inev_B) \leq \tfrac{4}{3}$
when the attack is mutual; both bounds are tight.
\end{theorem}

The $\tfrac{3}{2}$ bound is attained already under independent
play: the equilibrium $(\tfrac{1}{2}, \tfrac{1}{2}, 1)$ of
Example~\ref{ex:coh-fail}, whose marginals sum to $\tfrac{3}{2}$
along $A \attacks C$, induces a correlated equilibrium by
Lemma~\ref{lem:product}. The $\tfrac{4}{3}$ bound is not. On the
mutual attack, let $\hat\mu$ be uniform on the two stable
extensions $\{A\}$ and $\{B\}$ and on the conflicting profile
$\{A, B\}$. Each argument is safe with probability $\tfrac{1}{2}$
when asserted and never when withdrawn, so $\hat\mu$ is a
correlated equilibrium, and its marginals sum to $\tfrac{4}{3}$.
At every Nash equilibrium, the marginals along a mutual attack
sum to at most~$1$ (Lemma~\ref{lem:structure}(c)). Coherence thus fails \emph{inside} the polytope, not merely
at its independent points.

\subsection{Distributions over Stable Extensions}
\label{subsec:stable-dist}

By Theorem~\ref{thm:stable}, the pure Nash equilibria of
$G_{stab}(AF)$ are the profiles $s_E$ with $E \in \mathcal{S}(AF)$;
we accordingly identify $\Delta(\mathcal{S}(AF))$ with the set of
distributions $\mu \in \Delta(\Prof)$ such that $\supp(\mu)
\subseteq \{s_E \mid E \in \mathcal{S}(AF)\}$.

\begin{definition}[Ex post correlated equilibrium]
\label{def:expost}
A distribution $\mu \in \Delta(\Prof)$ is an \emph{ex post
correlated equilibrium} of $G_{stab}(AF)$ if every profile
$s \in \supp(\mu)$ is a pure Nash equilibrium of $G_{stab}(AF)$,
that is, obedience survives full disclosure of the drawn
profile, not only of one's own recommendation.
\end{definition}

\begin{proposition}[Distributions over stable extensions]
\label{prop:stable-ce}
Let $AF = (Arg, \attacks)$ be an AF and $\mu \in \Delta(\Prof)$.
The following are equivalent:
\begin{enumerate}
  \item[(1)] $\mu \in \Delta(\mathcal{S}(AF))$;
  \item[(2)] for every $A \in Arg$:
        $\mu(\inev_A \setminus \Safe_A) = 0$ and
        $\mu(\outev_A \cap \Safe_A) = 0$;
  \item[(3)] $\mu$ is an ex post correlated equilibrium of
        $G_{stab}(AF)$.
\end{enumerate}
Moreover, each of these conditions implies
$\mu \in \CE(G_{stab}(AF))$; in particular,
$\Delta(\mathcal{S}(AF)) \subseteq \CE(G_{stab}(AF))$.
\end{proposition}

The ex post condition owes nothing to argumentation. In every
finite game, the distributions over pure Nash equilibria are
correlated equilibria and form a face of the polytope. It is public
correlation over pure equilibria \citep{Aumann1974}, in which
obedience survives disclosure of the whole draw, and the term
``ex post'' is that of robust mechanism design
\citep{BergemannMorris2005}.
Proposition~\ref{prop:stable-ce} thus characterises the object that
\citet{ThimmBaroniGiacominVicig2017} posit by an independently
motivated solution concept. In this sense we \emph{derive} it.

\begin{corollary}
\label{cor:ce-structure}
Let $AF = (Arg, \attacks)$ be an AF.
\begin{enumerate}
  \item[(a)] $\CE(G_{stab}(AF)) \neq \emptyset$, even when
        $\mathcal{S}(AF) = \emptyset$; by contrast,
        $\Delta(\mathcal{S}(AF)) = \emptyset$ if and only if
        $\mathcal{S}(AF) = \emptyset$.
  \item[(b)] $\Delta(\mathcal{S}(AF))$ is a \emph{face} of the
        polytope $\CE(G_{stab}(AF))$; its extreme points are the
        Dirac measures on stable profiles, i.e.\ exactly the pure
        Nash equilibria of $G_{stab}(AF)$.
\end{enumerate}
\end{corollary}

The inclusion is strict on both sides of independence: on the
mutual attack, the uniform product measure of the mixed
equilibrium $(\tfrac{1}{2}, \tfrac{1}{2})$ charges the
non-conflict-free profile $\{A, B\}$ (Lemma~\ref{lem:product}),
and $\hat\mu$ even violates COH.

\subsection{Justifiability of Distributions over Stable Extensions}

We now connect Proposition~\ref{prop:stable-ce} to the epistemic
postulates. Recall that every
$\mu \in \Delta(\Prof)$ is a probability function in the sense of
Definition~\ref{def:probfun}, with $P_\mu(A) = \mu(\inev_A)$.

\begin{proposition}[Justifiability]
\label{prop:jus}
Let $AF = (Arg, \attacks)$ be an AF with
$\mathcal{S}(AF) \neq \emptyset$, and let
$\mu \in \Delta(\mathcal{S}(AF))$. Then $\mu$, regarded as a
probability function on $Arg$, satisfies COH, SFOU, FOU, SOPT,
OPT and RAT. In particular,
\[
  \Delta(\mathcal{S}(AF)) \;\subseteq\; \PF_{\mathrm{JUS}}(AF).
\]
\end{proposition}

Proposition~\ref{prop:jus} cannot be relaxed from
$\Delta(\mathcal{S}(AF))$ to $\CE(G_{stab}(AF))$, and not only
because of independent play: the product measure induced by the
Nash equilibrium $(\tfrac{1}{2}, \tfrac{1}{2}, 1)$ of
Example~\ref{ex:coh-fail} violates COH, and so does $\hat\mu$. The attack laws now line up as a
three-rung ladder: independent equilibria bound the product,
$p^*_A\, p^*_B \leq \tfrac{1}{2}$
(Theorem~\ref{thm:classification}(iii)); correlated equilibria
bound the conditional,
$\mu(\inev_A \mid \inev_B) \leq \tfrac{1}{2}$
(Theorem~\ref{thm:attack-law}); the stable face excludes,
$\mu(\inev_A \cap \inev_B) = 0$ along every attack
(Proposition~\ref{prop:stable-ce}(2)), the conditional bound
falling to $0$. Additive coherence sits
between the last two rungs: satisfied on the face
(Proposition~\ref{prop:jus}), violated in the polytope.

\emph{Strictness of Proposition~\ref{prop:jus}.} By linearity of
marginalisation, the image of $\Delta(\mathcal{S}(AF))$ under the
marginal map $\mu \mapsto (P_\mu(A))_{A \in Arg}$ is the convex
hull $\mathrm{conv}\{x_E \mid E \in \mathcal{S}(AF)\}$, $x_E$
being the indicator vector of $E$. Its
inclusion in the marginal projection of $\PF_{\mathrm{JUS}}(AF)$ is
strict in general, for two distinct reasons. First, when no stable
extension exists: for the $3$-cycle
$A \attacks B \attacks C \attacks A$ we have
$\mathcal{S}(AF) = \emptyset$, yet
$P(A) = P(B) = P(C) = \tfrac{1}{2}$ is justifiable (COH and OPT
hold with equality along each attack), so
$\PF_{\mathrm{JUS}}(AF) \neq \emptyset$. Second, even when stable
extensions exist: for $AF = (\{A, B, C\}, \{A \attacks B,
B \attacks A, A \attacks C, B \attacks C\})$ we have
$\mathcal{S}(AF) = \{\{A\}, \{B\}\}$, so every element of
$\mathrm{conv}\{x_E\}$ has $P(C) = 0$, yet
$P(A) = P(B) = P(C) = \tfrac{1}{2}$ is justifiable (COH with
equality along each attack; OPT for $C$: $\tfrac{1}{2} \geq 0$).
Theorems~\ref{thm:grounded-ce} and~\ref{thm:attack-law} bound the
marginal image of $\CE(G_{stab}(AF))$, which pins
the grounded labelling and obeys the conditional attack law, and
$\hat\mu$ shows that this image
is not contained in the coherent region; its exact
characterisation, and that of its justifiable part, remain open.

\emph{Epistemic reading.} Proposition~\ref{prop:stable-ce} and
Proposition~\ref{prop:jus} together give the epistemic approach
of \citet{HunterThimm2017} a game-theoretic selection criterion:
among all probability functions on $Arg$, those in
$\Delta(\mathcal{S}(AF))$ are exactly the belief states that a
mediator can induce so that obedience is \emph{ex post}
rational for every argument, and all of them are justifiable.
When $\supp(\mu) = \{s_E \mid E \in \mathcal{S}(AF)\}$ (full
support over the stable extensions), the marginals interpolate
between the classical regimes, $P_\mu(A) = 1$ for sceptical and
$P_\mu(A) > 0$ for credulous acceptance under stable semantics. Its Dirac elements, congruent to the stable labellings, are
exactly the \emph{binary} justifiable functions, hence, when
$\mathcal{S}(AF) \neq \emptyset$, the justifiable functions of
minimal entropy \citep{HunterThimm2017}; the mixtures studied here
are their convex completion.

\section{Discussion and Perspectives}
\label{sec:discussion}

\subsection{Divergence from Complete Labellings}

The mixed baseline does not reduce to the three-valued semantics
of complete labellings \citep{Caminada2006} under the standard
congruence $in \mapsto 1$, $out \mapsto 0$,
$undec \mapsto \tfrac{1}{2}$ of \citet{HunterThimm2017}.

\begin{proposition}[Complete labellings vs Nash equilibria]
\label{prop:labellings}
Let $L$ be a complete labelling of $AF$ and $p_L \in
[0,1]^{Arg}$ the congruent profile, where $p_L(A)$ is $1$, $0$ or
$\tfrac{1}{2}$ according as $L(A)$ is $in$, $out$ or $undec$. Then $p_L$
is a Nash equilibrium of $G_{stab}(AF)$ if and only if every
argument $A$ with $L(A) = undec$ has \emph{exactly one} attacker
$B$ with $L(B) = undec$.
\end{proposition}

\begin{example}
\label{ex:two-cycles}
Let $Arg = \{A, B, C, D, E\}$ with $A \attacks B$,
$B \attacks A$, $C \attacks D$, $D \attacks C$, $A \attacks E$
and $C \attacks E$. The grounded labelling is everywhere $undec$
and complete, but $E$ has \emph{two} $undec$ attackers, so the
congruent profile is not a Nash equilibrium:
$U_E(in) = 2(\tfrac{1}{2})^2 - 1 < 0$ forces $p_E = 0$, and
$(\tfrac{1}{2}, \tfrac{1}{2}, \tfrac{1}{2}, \tfrac{1}{2}, 0)$ is
one. As in Example~\ref{ex:opt-fail}, multiplicative risk
aggregation penalises multiple uncertain attackers, where
three-valued and additive frameworks do not.
\end{example}

\subsection{Uncertain Attacks: Incomplete and Probabilistic AFs}

When attacks are uncertain, as in incomplete AFs
\citep{Baumeister2018}, $G_{stab}(AF)$ extends to a Bayesian game:
independent attack probabilities $q_{BA}$ turn \eqref{eq:uin} into
$U_A(in, p_{-A}) = 2 \prod_{B \in \Att(A)} (1 - q_{BA}\, p_B) - 1$,
recovering the present framework at $q \equiv 1$ and yielding, with
the general payoffs above, a family of threshold-based
probabilistic stable semantics, left for future work.

\subsection{Scope and Limitations}

Three limitations bound the construction. It derives the stable
and grounded semantics, where the probabilities-on-extensions
account of \citet{ThimmBaroniGiacominVicig2017} spans several;
whether a payoff variant or a different solution concept yields
the preferred or semi-stable extensions is open, and
Proposition~\ref{prop:labellings} already rules out the naive
congruence with complete labellings. It is not a computational
shortcut. On the stable face, deciding whether $\mu(\inev_A)$ can
be positive is credulous acceptance, which is NP-complete
\citep{DvorakDunne2018}.
Finally, its partiality is inherited rather than introduced: when
$\mathcal{S}(AF) = \emptyset$, as on odd cycles, there are no pure
equilibria and the face $\Delta(\mathcal{S}(AF))$ is empty
(Corollary~\ref{cor:ce-structure}(a)); mixed and correlated
equilibria persist \citep{Nash1950}, still bound by the conditional
attack law, but a derivation of stable semantics is necessarily
silent where stable semantics is.

\section{Conclusion}
\label{sec:conclusion}

We introduced $G_{stab}(AF)$, a canonical game whose players are
the arguments, and used its solution concepts to align three
readings of argumentation: the stable and grounded semantics as
(pure) Nash equilibria, the Hunter--Thimm postulates as properties
of mixed equilibria, and the distribution-over-extensions object as
a face of the correlated-equilibrium polytope. The recurring lesson
is that independence breaks coherence, while correlation over the
stable extensions restores it. Several questions remain open: the exact marginal image of the
correlated-equilibrium polytope (bounded by
Theorems~\ref{thm:grounded-ce} and~\ref{thm:attack-law}) and its
justifiable part, including deciding whether a given marginal
vector is realisable; the complexity of optimising over
$\CE(G_{stab}(AF))$, against known results for (probabilistic)
argumentation \citep{FazzingaFlescaParisi2015,DvorakDunne2018};
and the uncertain-attack extensions sketched in the discussion.

\section*{Acknowledgments}
This work was carried out during the author's PhD at CRIL and
revised at King's College London. It benefited from the support of
both institutions.

\bibliography{CameraReadyAAAI27}

\iftechreport
\clearpage
\section*{Technical Appendix}
\noindent This appendix collects the proofs deferred from the main text; theorem numbers refer to the main text.

\subsection*{Proof of Theorem~\ref{thm:stable}}
\begin{proof}
\textbf{($\Rightarrow$) Every stable extension gives a Nash equilibrium.}

Let $E \in \mathcal{S}(AF)$ and consider the pure profile $s^*_E$.
We verify the Nash conditions for each argument $A$.

\textit{Case $A \in E$:}
Since $E$ is conflict-free, no argument in $E$ attacks another.
Thus for all $B \in \Att(A)$: $B \notin E$, hence $s^*_E(B) = out$.
Therefore:
\[
u_A(s^*_E) = +1
\]
Deviating to $out$ yields $u_A(out, s^*_{E,-A}) = 0 < 1$.
No profitable deviation.

\textit{Case $A \notin E$:}
Since $E$ is stable, every argument outside $E$ is attacked by
some member of $E$. So there exists $B \in E$ with $B \attacks A$,
i.e., $B \in \Att(A)$ and $s^*_E(B) = in$.
Therefore:
\[
u_A(s^*_E) = 0
\]
Deviating to $in$ yields $u_A(in, s^*_{E,-A}) = -1 < 0$
(since attacker $B$ is $in$). No profitable deviation.

\textbf{($\Leftarrow$) Every pure Nash equilibrium gives a stable extension.}

Let $s^*$ be a pure Nash equilibrium of $G_{stab}(AF)$ and define
$E = \{A \in Arg \mid s^*(A) = in\}$.

\textit{$E$ is conflict-free:}
Suppose for contradiction that $A, B \in E$ with $A \attacks B$.
Since $s^*(A) = in$ and $A \in \Att(B)$:
\[
u_B(s^*) = -1
\]
But deviating to $out$ gives $u_B(out, s^*_{-B}) = 0 > -1$.
This is a profitable deviation for $B$, contradicting Nash.
Hence no such pair $(A, B)$ exists.

\textit{$E$ attacks all arguments outside $E$:}
Let $A \notin E$, so $s^*(A) = out$ and $u_A(s^*) = 0$.
By the Nash condition \eqref{eq:out} for $A$ playing $out$:
\[
  U_A(in,\; s^*_{-A}) \leq 0
\]
Since $s^*$ is a \emph{pure} profile, every $p^*_B \in \{0,1\}$,
so the expected utility \eqref{eq:uin} takes only integer values:
\[
  U_A(in,\; s^*_{-A}) =
  \begin{cases}
    +1 & \text{if } \forall B\!\in\!\Att(A)\!:\, s^*(B)\!=\!out,\\
    -1 & \text{if } \exists B\!\in\!\Att(A)\!:\, s^*(B)\!=\!in.
  \end{cases}
\]
Since $U_A(in,\; s^*_{-A}) \leq 0$, the value $+1$ is excluded.
Hence some $B \in \Att(A)$ has $s^*(B) = in$, i.e., $B \in E$
attacks $A$.
\end{proof}

\subsection*{Proof of Lemma~\ref{lem:structure}}
\begin{proof}
\textbf{(a)} If $\Att(A) = \emptyset$, then by \eqref{eq:uin}:
$U_A(in) = 2 \cdot 1 - 1 = 1 > 0$.
Condition \eqref{eq:out} rules out $p^*_A = 0$ (since $U_A(in) > 0$).
Condition \eqref{eq:mixed} rules out $p^*_A \in (0,1)$ (since
$U_A(in) \neq 0$). Therefore $p^*_A = 1$.

\textbf{(b)} If $p^*_A > 0$: either $p^*_A = 1$ and \eqref{eq:in}
gives $U_A(in) \geq 0$, or $p^*_A \in (0,1)$ and \eqref{eq:mixed}
gives $U_A(in) = 0$. In both cases:
\[
2\prod_{B \in \Att(A)}(1-p^*_B) - 1 \geq 0
\;\Longrightarrow\;
\prod_{B \in \Att(A)}(1-p^*_B) \geq \tfrac{1}{2}
\]

\textbf{(c)} Since $A \attacks C$, we have $A \in \Att(C)$, so:
\[
U_C(in, p^*_{-C}) = 2\prod_{B \in \Att(C)}(1-p^*_B) - 1
\leq 2(1-p^*_A) - 1
\]
If $p^*_A > \tfrac{1}{2}$: $U_C(in) \leq 2(1 - p^*_A) - 1 < 0$.
By \eqref{eq:mixed} and \eqref{eq:in}: $p^*_C = 0$.
\end{proof}

\subsection*{Proof of Theorem~\ref{thm:grounded-in}}
\begin{proof}
We proceed by induction on the rank $k \geq 1$ such that
$A \in S_k \setminus S_{k-1}$ (with $S_0 = \emptyset$).

\textbf{Base case ($k = 1$):}
$A \in S_1$ means $\Att(A) = \emptyset$.
By Lemma~\ref{lem:structure}(a): $p^*_A = 1$.

\textbf{Inductive step:}
Assume the result holds for all $A' \in S_{k-1}$, i.e.,
$p^*_{A'} = 1$ for all $A' \in S_{k-1}$.

Let $A \in S_k \setminus S_{k-1}$. By definition of $S_k$,
every $B \in \Att(A)$ is attacked by some $C \in S_{k-1}$:
\[
\forall B \in \Att(A),\; \exists C \in S_{k-1} : C \attacks B
\]
By the inductive hypothesis, $p^*_C = 1$ for each such $C$.
Since $C \attacks B$ and $p^*_C = 1 > \tfrac{1}{2}$,
Lemma~\ref{lem:structure}(c) gives $p^*_B = 0$.

This holds for every $B \in \Att(A)$, so $p^*_B = 0$ for all
$B \in \Att(A)$. Therefore:
\begin{align*}
U_A(in,\; p^*_{-A})
 &= 2\prod_{B \in \Att(A)}(1 - p^*_B) - 1\\
 &= 2\prod_{B \in \Att(A)}(1 - 0) - 1 = 1 > 0.
\end{align*}
By \eqref{eq:out} and \eqref{eq:mixed}: $p^*_A = 1$.
\end{proof}

\subsection*{Proof of Theorem~\ref{thm:classification}}
\begin{proof}
(i) is Lemma~\ref{lem:structure}(a): every unattacked argument has
$p^*_A = 1$.

(ii) is Lemma~\ref{lem:structure}(c), and implies RAT a fortiori
($p^*_B = 0 \leq \tfrac{1}{2}$).

(iii) If $p^*_B = 0$ the product is $0$ and there is nothing to
prove. If $p^*_B > 0$, Lemma~\ref{lem:structure}(b) applied to $B$
gives $\prod_{C \in \Att(B)}(1 - p^*_C) \geq \tfrac{1}{2}$. No
factor of this product can vanish, so for the factor indexed by
$C = A$ (recall $A \in \Att(B)$):
\begin{align*}
  1 - p^*_A
  &= \frac{\prod_{C \in \Att(B)}(1 - p^*_C)}
          {\prod_{C \in \Att(B) \setminus \{A\}}(1 - p^*_C)}\\
  &\geq \prod_{C \in \Att(B)}(1 - p^*_C) \;\geq\; \tfrac{1}{2},
\end{align*}
where the first inequality holds because the denominator is a
product of factors in $(0,1]$. Hence $p^*_A \leq \tfrac{1}{2}$ and
$p^*_A \, p^*_B \leq \tfrac{1}{2} \cdot 1 = \tfrac{1}{2}$.

(iv) is established by Examples~\ref{ex:coh-fail}
and~\ref{ex:opt-fail}, together with the quasi-strict profile
given between them. The equilibrium of Example~\ref{ex:opt-fail}
is itself quasi-strict: $C$ has a unique best response and the
other four arguments are indifferent and mix.
\end{proof}

\subsection*{Proof of Proposition~\ref{prop:ce-char}}
\begin{proof}
Each player $A$ has exactly two pure strategies, so the
conditions \eqref{eq:ce-def} with $x = y$ are trivial and exactly
two non-trivial conditions remain per player.

\emph{Condition $(x, y) = (in, out)$.}
For $s \in \inev_A$ we have, by \eqref{eq:u-events},
$u_A(s) = +1$ if $s \in \Safe_A$ and $u_A(s) = -1$ otherwise,
while $u_A(out, s_{-A}) = 0$. Hence the left-hand side of
\eqref{eq:ce-def} equals
\begin{align*}
  &(+1)\,\mu(\inev_A \cap \Safe_A) + (-1)\,\mu(\inev_A \setminus \Safe_A)\\
  &\qquad = 2\,\mu(\inev_A \cap \Safe_A) - \mu(\inev_A),
\end{align*}
so the condition is exactly \eqref{eq:c1}.

\emph{Condition $(x, y) = (out, in)$.}
For $s \in \outev_A$ we have $u_A(s) = 0$, and by
\eqref{eq:u-events-dev}, $u_A(in, s_{-A}) = +1$ if $s \in \Safe_A$ and
$-1$ otherwise (this is where irreflexivity is used: the deviation
does not alter membership in $\Safe_A$). Hence the left-hand side
of \eqref{eq:ce-def} equals
\begin{align*}
  &(0 - 1)\,\mu(\outev_A \cap \Safe_A) + (0 + 1)\,\mu(\outev_A \setminus \Safe_A)\\
  &\qquad = \mu(\outev_A) - 2\,\mu(\outev_A \cap \Safe_A),
\end{align*}
so the condition is exactly \eqref{eq:c2}.
\end{proof}

\subsection*{Proof of Lemma~\ref{lem:product}}
\begin{proof}
Recall $\pi_A = \prod_{B \in \Att(A)}(1 - p_B)$, so that
$U_A(in, p_{-A}) = 2\pi_A - 1$ by \eqref{eq:uin}. Under $\mu_p$,
the event $\Safe_A$ depends only on the coordinates in $\Att(A)$,
which exclude $A$ by irreflexivity; by independence,
\begin{align*}
  \mu_p(\inev_A \cap \Safe_A) &= p_A\, \pi_A, &
  \mu_p(\inev_A) &= p_A, \\
  \mu_p(\outev_A \cap \Safe_A) &= (1 - p_A)\, \pi_A, &
  \mu_p(\outev_A) &= 1 - p_A.
\end{align*}
Condition \eqref{eq:c1} becomes $p_A(2\pi_A - 1) \geq 0$, i.e.\
$p_A > 0 \Rightarrow U_A(in, p_{-A}) \geq 0$; condition
\eqref{eq:c2} becomes $(1 - p_A)(2\pi_A - 1) \leq 0$, i.e.\
$p_A < 1 \Rightarrow U_A(in, p_{-A}) \leq 0$. Their conjunction
is exactly \eqref{eq:mixed}--\eqref{eq:out}: if $p_A \in (0,1)$
both implications fire and force $U_A(in, p_{-A}) = 0$; if
$p_A = 1$ only the first is non-vacuous; if $p_A = 0$ only the
second.
\end{proof}

\subsection*{Proof of Theorem~\ref{thm:grounded-ce}}
\begin{proof}
We show by induction on $k$ that (i) $\mu(\inev_A) = 1$ for every
$A \in S_k$ and (ii) $\mu(\inev_B) = 0$ for every $B$ attacked by
$S_k$; the theorem follows since $S_\infty = \bigcup_k S_k$ and
$Arg$ is finite. For $k = 0$ both statements are vacuous. Assume
them for $S_k$ and let $A \in S_{k+1}$, so that every
$B \in \Att(A)$ is attacked by $S_k$; by (ii), $\mu(\inev_B) = 0$
for every such $B$. Then
\[
  \mu(\Prof \setminus \Safe_A)
  = \mu\Bigl(\bigcup_{B \in \Att(A)} \inev_B\Bigr)
  \leq \sum_{B \in \Att(A)} \mu(\inev_B) = 0,
\]
so $\Safe_A$ holds $\mu$-almost surely and
$\mu(\outev_A \cap \Safe_A) = \mu(\outev_A)$. Condition
\eqref{eq:c2} then reads $2\mu(\outev_A) \leq \mu(\outev_A)$,
forcing $\mu(\outev_A) = 0$, i.e.\ $\mu(\inev_A) = 1$, which is
(i) at $k+1$. For (ii), let $B$ be attacked by some
$A \in S_{k+1}$. By (i) at $k+1$, $\mu(\inev_A) = 1$; since
$A \in \Att(B)$, $\Safe_B \subseteq \Prof \setminus \inev_A$, so
$\mu(\Safe_B) = 0$, and condition \eqref{eq:c1} gives
$\mu(\inev_B) \leq 2\mu(\inev_B \cap \Safe_B) = 0$.
Theorem~\ref{thm:grounded-in} is recovered as the special case of
product measures (Lemma~\ref{lem:product}).
\end{proof}

\subsection*{Proof of Corollary~\ref{cor:ce-restriction}}
\begin{proof}
Write $L_{out}$ for the set of arguments attacked by $S_\infty$ and
$\Prof^* \subseteq \Prof$ for the profiles that assert every
argument of $S_\infty$ and withdraw every argument of $L_{out}$;
identify $\Prof^*$ with the profile space $\Prof_U$ of
$AF{\downarrow}U$. By Theorem~\ref{thm:grounded-ce}, every
$\mu \in \CE(G_{stab}(AF))$ satisfies $\mu(\Prof^*) = 1$ ($\Prof^*$
is a finite intersection of almost-sure events), so the
projection $\rho(\mu)$ under this identification is well defined,
affine and injective on measures carried by $\Prof^*$, with inverse
given by extending each profile with the grounded labelling.

We check that a measure $\mu$ carried by $\Prof^*$ lies in
$\CE(G_{stab}(AF))$ if and only if
$\rho(\mu) \in \CE(G_{stab}(AF{\downarrow}U))$. No argument of $U$
has an attacker in $S_\infty$ (it would lie in $L_{out}$), so the
attackers of $A \in U$ lie in $L_{out} \cup U$; since the arguments
of $L_{out}$ are withdrawn on $\Prof^*$, the event $\Safe_A$
coincides on $\Prof^*$ with the safety event of $A$ in
$AF{\downarrow}U$, and conditions \eqref{eq:c1}--\eqref{eq:c2} for
$A \in U$ under $\mu$ are verbatim the conditions for $\rho(\mu)$ in
the restricted game. For $A \in S_\infty$, every attacker of $A$
lies in $L_{out}$ (it is attacked by $S_\infty$ since $S_\infty$
defends $A$), so $\Safe_A$ holds $\mu$-almost surely,
\eqref{eq:c1} holds, and \eqref{eq:c2} is vacuous because
$\mu(\outev_A) = 0$. For $A \in L_{out}$, $\mu(\inev_A) = 0$ makes
\eqref{eq:c1} vacuous, and $\mu(\Safe_A) = 0$ (an attacker in
$S_\infty$ is asserted almost surely) gives \eqref{eq:c2}. The
constraints on $\mu$ thus reduce exactly to those on $\rho(\mu)$,
proving the isomorphism; the dimension claim follows since
$\Delta(\Prof_U)$ has dimension $2^{|U|} - 1$. If $U = \emptyset$,
then $\Prof^*$ is the single profile $s_{S_\infty}$; the grounded
labelling of an acyclic framework is total \citep{Dung1995}.
\end{proof}

\subsection*{Proof of Theorem~\ref{thm:attack-law}}
\begin{proof}
Since $A \in \Att(B)$, $\Safe_B \subseteq \Prof \setminus \inev_A$,
hence
$\mu(\inev_B \cap \Safe_B) \leq \mu(\inev_B \setminus \inev_A)$.
Condition \eqref{eq:c1} for $B$ gives
$\mu(\inev_B \setminus \inev_A) \geq \tfrac{1}{2}\mu(\inev_B)$,
i.e.\ $\mu(\inev_A \cap \inev_B) \leq \tfrac{1}{2}\mu(\inev_B)$.
For the additive bound,
$\mu(\inev_A) + \mu(\inev_B)
= \mu(\inev_A \cup \inev_B) + \mu(\inev_A \cap \inev_B)
\leq 1 + \tfrac{1}{2}\mu(\inev_B) \leq \tfrac{3}{2}$. If the
attack is mutual, the law applies in both directions, so
$m := \mu(\inev_A \cap \inev_B) \leq
\tfrac{1}{2}\min\{\mu(\inev_A), \mu(\inev_B)\} \leq \tfrac{s}{4}$
with $s := \mu(\inev_A) + \mu(\inev_B)$; then
$s \leq 1 + m \leq 1 + \tfrac{s}{4}$, i.e.\ $s \leq \tfrac{4}{3}$.

Tightness of $\tfrac{3}{2}$: on
$AF = (\{A, B, C\}, \{A \attacks B,\; B \attacks A,\;
A \attacks C\})$, the Nash equilibrium
$p^* = (\tfrac{1}{2}, \tfrac{1}{2}, 1)$ of
Example~\ref{ex:coh-fail} induces, by Lemma~\ref{lem:product}, a
product measure $\mu_{p^*} \in \CE(G_{stab}(AF))$, and along the
attack $A \attacks C$,
$\mu_{p^*}(\inev_A) + \mu_{p^*}(\inev_C) = \tfrac{1}{2} + 1 =
\tfrac{3}{2}$. The one-way bound is thus already attained under
independent play, whereas the $\tfrac{4}{3}$ witness below is
genuinely correlated: its marginals $(\tfrac{2}{3}, \tfrac{2}{3})$
would give the profile $\{A, B\}$ mass $\tfrac{4}{9}$ under
independence, not $\tfrac{1}{3}$.

Tightness of $\tfrac{4}{3}$: let
$AF = (\{A, B\}, \{A \attacks B, B \attacks A\})$ and $\hat\mu$ be
uniform on the profiles $\{A, B\}$, $\{A\}$ and $\{B\}$. Then
$\hat\mu(\inev_A) = \tfrac{2}{3}$ and
$\hat\mu(\inev_A \cap \Safe_A) = \hat\mu(\{A\}) = \tfrac{1}{3}
= \tfrac{1}{2}\hat\mu(\inev_A)$, saturating \eqref{eq:c1};
$\hat\mu(\outev_A \cap \Safe_A)$ is the mass of the empty profile,
$0$, giving \eqref{eq:c2}; symmetrically for $B$. Hence
$\hat\mu \in \CE(G_{stab}(AF))$ with
$\hat\mu(\inev_A) + \hat\mu(\inev_B) = \tfrac{4}{3}$.
\end{proof}

\subsection*{Proof of Proposition~\ref{prop:stable-ce}}
\begin{proof}
\textbf{(1) $\Rightarrow$ (2).}
Let $s \in \supp(\mu)$, so $E_s \in \mathcal{S}(AF)$.
If $s \in \inev_A$, then $A \in E_s$; since $E_s$ is
conflict-free, no $B \in \Att(A)$ belongs to $E_s$, i.e.\
$s(B) = out$ for all $B \in \Att(A)$, hence $s \in \Safe_A$.
Thus $\inev_A \cap \supp(\mu) \subseteq \Safe_A$, which gives
$\mu(\inev_A \setminus \Safe_A) = 0$.
If $s \in \outev_A$, then $A \notin E_s$; since $E_s$ is stable,
some $B \in E_s$ attacks $A$, i.e.\ $s(B) = in$ for some
$B \in \Att(A)$, hence $s \notin \Safe_A$. Thus
$\outev_A \cap \Safe_A \cap \supp(\mu) = \emptyset$, which gives
$\mu(\outev_A \cap \Safe_A) = 0$.

\textbf{(2) $\Rightarrow$ (1).}
Let $s \in \supp(\mu)$ and $E = E_s$; we show that $E$ is stable.
\emph{Conflict-freeness:} suppose $A, B \in E$ with
$B \attacks A$. Then $s \in \inev_A$ and $s \notin \Safe_A$
(its attacker $B$ plays $in$), so $s \in \inev_A \setminus
\Safe_A$ with $\mu(s) > 0$, contradicting
$\mu(\inev_A \setminus \Safe_A) = 0$.
\emph{Attack on the outside:} let $A \notin E$, so
$s \in \outev_A$. From $\mu(\outev_A \cap \Safe_A) = 0$ and
$\mu(s) > 0$ we get $s \notin \Safe_A$, i.e.\ there is
$B \in \Att(A)$ with $s(B) = in$; then $B \in E$ and
$B \attacks A$.

\textbf{(1) $\Leftrightarrow$ (3).}
Immediate from Theorem~\ref{thm:stable}: a profile $s$ is a pure
Nash equilibrium of $G_{stab}(AF)$ if and only if
$E_s \in \mathcal{S}(AF)$.

\textbf{(2) $\Rightarrow$ CE.}
Condition (2) gives $\mu(\inev_A \cap \Safe_A) = \mu(\inev_A)
\geq \frac{1}{2}\mu(\inev_A)$, which is \eqref{eq:c1}, and
$\mu(\outev_A \cap \Safe_A) = 0 \leq \frac{1}{2}\mu(\outev_A)$,
which is \eqref{eq:c2}. By Proposition~\ref{prop:ce-char},
$\mu \in \CE(G_{stab}(AF))$.
\end{proof}

\subsection*{Proof of Corollary~\ref{cor:ce-structure}}
\begin{proof}
(a) By Nash's theorem, the finite game $G_{stab}(AF)$ has a
(possibly mixed) Nash equilibrium $p^*$, and $\mu_{p^*} \in
\CE(G_{stab}(AF))$ by Lemma~\ref{lem:product}; the second claim
is immediate. (b) The linear functional
$\ell(\mu) = \sum_{s:\, E_s \notin \mathcal{S}(AF)} \mu(s)$
satisfies $\ell \geq 0$ on the simplex $\Delta(\Prof)$, hence on
$\CE(G_{stab}(AF))$, so $F = \{\mu \in \CE(G_{stab}(AF)) \mid
\ell(\mu) = 0\}$ is a face of $\CE(G_{stab}(AF))$. Now
$\ell(\mu) = 0$ if and only if $\supp(\mu)$ consists of stable
profiles, i.e.\ $\mu \in \Delta(\mathcal{S}(AF))$; since
$\Delta(\mathcal{S}(AF)) \subseteq \CE(G_{stab}(AF))$ by
Proposition~\ref{prop:stable-ce}, we get
$F = \Delta(\mathcal{S}(AF))$. Its extreme points are the extreme
points of a sub-simplex, namely the Dirac measures
$\delta_{s_E}$ with $E \in \mathcal{S}(AF)$, which are the pure
Nash equilibria of $G_{stab}(AF)$ by Theorem~\ref{thm:stable}.
\end{proof}

\subsection*{Proof of Proposition~\ref{prop:jus}}
\begin{proof}
For $E \subseteq Arg$ let $x_E \in \{0,1\}^{Arg}$ denote its
indicator vector. Write $\mu(E)$ for the mass that $\mu$ assigns
to the profile $s_E$, so that
$P_\mu(A) = \sum_{E \in \mathcal{S}(AF)} \mu(E)\, x_E(A)$.
We first record three pointwise inequalities, valid for every
$E \in \mathcal{S}(AF)$:
\begin{enumerate}
  \item[(i)] for every attack $A \attacks B$:
        $x_E(A) + x_E(B) \leq 1$. Indeed, $E$ is conflict-free,
        so $A$ and $B$ cannot both belong to $E$.
  \item[(ii)] for every $A$ with $\Att(A) = \emptyset$:
        $x_E(A) = 1$. Indeed, if $A \notin E$ then, by stability,
        some member of $E$ attacks $A$, contradicting
        $\Att(A) = \emptyset$.
  \item[(iii)] for every $A \in Arg$:
        $x_E(A) + \sum_{B \in \Att(A)} x_E(B) \geq 1$. Indeed,
        if $A \in E$ the first term is $1$; if $A \notin E$ then,
        by stability, some $B \in E \cap \Att(A)$ exists and the
        sum is at least $1$.
\end{enumerate}
Each postulate now follows by averaging the corresponding
pointwise inequality with the weights $\mu(E)$, $E \in
\mathcal{S}(AF)$, since each marginal $P_\mu(A)$ is the
$\mu$-average of $x_E(A)$:

\emph{COH.} Averaging (i):
$P_\mu(A) + P_\mu(B) \leq 1$ for every $A \attacks B$, i.e.\
$P_\mu(A) \leq 1 - P_\mu(B)$.

\emph{FOU, SFOU.} Averaging (ii): $P_\mu(A) = 1$ for every
unattacked $A$; SFOU follows a fortiori.

\emph{OPT, SOPT.} Averaging (iii):
$P_\mu(A) \geq 1 - \sum_{B \in \Att(A)} P_\mu(B)$ for every
$A \in Arg$; SOPT is the restriction of this inequality to
attacked arguments.

\emph{RAT.} From COH: if $A \attacks B$ and $P_\mu(A) >
\tfrac{1}{2}$, then $P_\mu(B) \leq 1 - P_\mu(A) <
\tfrac{1}{2}$. (This is the inclusion
$\PF_{\mathrm{COH}}(AF) \subseteq \PF_{\mathrm{RAT}}(AF)$ recalled
in the preliminaries.)

Since JUS is by definition the conjunction of COH and OPT, the
inclusion $\Delta(\mathcal{S}(AF)) \subseteq
\PF_{\mathrm{JUS}}(AF)$ follows.
\end{proof}

\subsection*{Proof of Proposition~\ref{prop:labellings}}
\begin{proof}
If $L(A) = in$, completeness gives $L(B) = out$ for all
$B \in \Att(A)$, so $U_A(in, p_{L,-A}) = 2 \cdot 1 - 1 = 1 \geq
0$ and \eqref{eq:in} holds. If $L(A) = out$, some attacker is
$in$, so the product in \eqref{eq:uin} has a zero factor,
$U_A(in, p_{L,-A}) = -1 \leq 0$, and \eqref{eq:out} holds. If
$L(A) = undec$, completeness gives: no attacker is $in$, and
$m_A \geq 1$ attackers are $undec$ (the rest are $out$); hence
$U_A(in, p_{L,-A}) = 2 (\tfrac{1}{2})^{m_A} - 1$, and the
indifference condition \eqref{eq:mixed} for
$p_L(A) = \tfrac{1}{2} \in (0,1)$ holds if and only if
$m_A = 1$. The first two cases hold unconditionally, so $p_L$ is
a Nash equilibrium if and only if $m_A = 1$ for every $undec$
argument $A$.
\end{proof}
\subsection*{General Payoffs}
\noindent Fix $a, b > 0$ and let $G^{a,b}_{stab}(AF)$ pay $+a$ to an
argument asserted with no asserted attacker, $-b$ to an argument
asserted with an asserted attacker, and $0$ to a withdrawn one.
Write $\theta = \frac{b}{a+b}$, so that $1 - \theta = \frac{a}{a+b}$
and $0 < \theta < 1$. Under a mixed profile $p$,
\[
  U_A(in, p_{-A}) = a\pi_A - b(1 - \pi_A) = (a+b)(\pi_A - \theta),
\]
and the Nash conditions \eqref{eq:mixed}--\eqref{eq:out} keep their
form. The computation in the proof of
Proposition~\ref{prop:ce-char} shows that $\mu \in \Delta(\Prof)$ is
a correlated equilibrium of $G^{a,b}_{stab}(AF)$ if and only if, for
every $A \in Arg$,
\begin{align*}
  \mu(\inev_A \cap \Safe_A) &\geq \theta\,\mu(\inev_A), \\
  \mu(\outev_A \cap \Safe_A) &\leq \theta\,\mu(\outev_A).
\end{align*}
On a product measure $\mu_p$ these read
$p_A(\pi_A - \theta) \geq 0$ and $(1 - p_A)(\pi_A - \theta) \leq 0$,
so Lemma~\ref{lem:product} holds in $G^{a,b}_{stab}(AF)$ with the
same proof.

\emph{Structural lemma.} Let $p^*$ be a Nash equilibrium of
$G^{a,b}_{stab}(AF)$. (a) If $\Att(A) = \emptyset$ then
$\pi_A = 1 > \theta$, so $p^*_A = 1$. (b) If $p^*_A > 0$ then
$\pi_A \geq \theta$. (c) If $A \attacks C$ and
$p^*_A > 1 - \theta$ then $\pi_C \leq 1 - p^*_A < \theta$, so
$p^*_C = 0$. These are the three items of
Lemma~\ref{lem:structure}, with $\theta$ in place of $\tfrac{1}{2}$
in (b) and $1 - \theta$ in place of $\tfrac{1}{2}$ in (c).

\emph{Invariant statements.} The proof of
Theorem~\ref{thm:stable} uses only the signs of the payoffs. The
proof of Theorem~\ref{thm:grounded-in} uses item (a) and item (c)
at $p^*_A = 1$, and $1 > 1 - \theta$. The proof of
Theorem~\ref{thm:grounded-ce} uses the two conditions above only to
infer $\mu(\outev_A) = 0$ from
$\mu(\outev_A) \leq \theta\,\mu(\outev_A)$ and $\mu(\inev_B) = 0$
from $\theta\,\mu(\inev_B) \leq 0$, which hold for every
$\theta \in (0,1)$. Hence Theorems~\ref{thm:stable},
\ref{thm:grounded-in} and~\ref{thm:grounded-ce} hold in
$G^{a,b}_{stab}(AF)$, and so does FOU. Conditions (1) and (2) of
Proposition~\ref{prop:stable-ce} do not involve the payoffs, pure
Nash equilibria depend only on their signs, and the implication to
correlated equilibrium uses only the conditional probabilities $1$
and $0$. Hence Proposition~\ref{prop:stable-ce},
Corollary~\ref{cor:ce-structure} and Proposition~\ref{prop:jus}
hold as well.

\emph{The two bounds.} Let $A \attacks B$ and let $p^*$ be a Nash
equilibrium. If $p^*_B > 0$ then, by (b),
$1 - p^*_A \geq \pi_B \geq \theta$, so
$p^*_A\, p^*_B \leq p^*_A \leq \frac{a}{a+b}$. If $p^*_B = 0$ the
bound is trivial. Let now $\mu$ be a correlated equilibrium. Since
$\Safe_B \subseteq \outev_A$,
\[
  \mu(\inev_B \cap \outev_A) \geq \mu(\inev_B \cap \Safe_B)
  \geq \theta\,\mu(\inev_B),
\]
so $\mu(\inev_A \cap \inev_B) \leq \frac{a}{a+b}\,\mu(\inev_B)$.
The derivation in the proof of Theorem~\ref{thm:attack-law}, with
$1 - \theta$ in place of $\tfrac{1}{2}$, then gives
$\mu(\inev_A) + \mu(\inev_B) \leq 1 + \frac{a}{a+b}$ along every
attack and
$\mu(\inev_A) + \mu(\inev_B) \leq \frac{2(a+b)}{a+2b}$ when the
attack is mutual. All four bounds are attained. On
$AF = (\{A, A', B\}, \{A \attacks A', A' \attacks A, A \attacks B\})$
the profile $q = (1 - \theta, 1 - \theta, 1)$ is a Nash
equilibrium: $\pi_A = \pi_{A'} = \pi_B = \theta$, so every argument
is indifferent. It has $q_A\, q_B = \frac{a}{a+b}$, and its product
measure has
$\mu_q(\inev_A \cap \inev_B) = \frac{a}{a+b}\,\mu_q(\inev_B)$ and
$\mu_q(\inev_A) + \mu_q(\inev_B) = 1 + \frac{a}{a+b}$. On the
mutual attack, the measure with mass $\frac{\theta}{1+\theta}$ on
$\{A\}$ and on $\{B\}$ and mass $\frac{1-\theta}{1+\theta}$ on
$\{A, B\}$ is a correlated equilibrium whose marginals sum to
$\frac{2(a+b)}{a+2b}$.

\emph{Failures of the additive postulates.} The profile $q$
violates COH along $A \attacks B$, since $q_A > 0 = 1 - q_B$. On
$AF = (\{X, Y, B, C\}, \{X \attacks Y, Y \attacks X, X \attacks B,
B \attacks C\})$ let $p_X = p_Y = 1 - \theta$, $p_B = t$ with
$\max(\theta, 1 - \theta) < t < 1$, and $p_C = 0$. Then
$\pi_X = \pi_Y = \pi_B = \theta$ and $\pi_C = 1 - t < \theta$, so
$p$ is a Nash equilibrium. It is quasi-strict: $X$, $Y$ and $B$
are indifferent and mix, and $C$ has a unique best response. SOPT
requires $p_C \geq 1 - t > 0$. Hence SOPT, OPT and JUS fail. COH
fails as well along $X \attacks B$, since
$p_X + p_B = 1 - \theta + t > 1$.

\emph{RAT.} Suppose $b \geq a$, so that $1 - \theta \leq \tfrac{1}{2}$.
If $A \attacks B$ and $p^*_A > \tfrac{1}{2}$ then
$p^*_A > 1 - \theta$ and (c) gives $p^*_B = 0$. RAT holds, in the
strengthened form of Theorem~\ref{thm:classification}(ii). Suppose
$a > b$, so that $1 - \theta > \tfrac{1}{2}$. The equilibrium $q$
above has $q_A > \tfrac{1}{2}$ and $q_B = 1$, and RAT fails. Hence
RAT holds at every Nash equilibrium of $G^{a,b}_{stab}(AF)$, for
every $AF$, if and only if $b \geq a$.

\subsection*{Mixtures of Pure Equilibria}
\noindent Let $G$ be a finite game. A Dirac measure on a pure Nash
equilibrium is a correlated equilibrium and $\CE(G)$ is convex, so
every distribution over pure Nash equilibria is a correlated
equilibrium. The set of these distributions is the set of
$\mu \in \CE(G)$ such that $\mu(s) = 0$ for every pure profile $s$
that is not a Nash equilibrium. The inequality
$\sum_s \mu(s) \geq 0$, the sum ranging over these profiles, is
valid on $\CE(G)$, and this set is where it holds with equality.
It is therefore a face of $\CE(G)$, possibly empty.

\subsection*{Computational Verification}

All claims of finite scope have been verified in \emph{exact
rational arithmetic} (no floating point is involved at any
stage), enumerating the irreflexive AFs on $n$ arguments, of
which there are $2^{n(n-1)}$, i.e.\ $4$, $64$ and $4{,}096$ for
$n = 2, 3, 4$.

\begin{proposition}[Exhaustive and exact verification]
\label{prop:verification}
The verifications listed in Table~\ref{tab:verification} were
carried out, with no failures.
\end{proposition}

\begin{table*}[t]
\centering
\small
\setlength{\tabcolsep}{5pt}
\begin{tabular}{@{}lll@{}}
\toprule
Claim & Scope & Tests \\
\midrule
Thm~\ref{thm:stable} ($\mathcal{S}(AF) =$ pure NE)
  & all $4{,}164$ AFs, $2 \leq n \leq 4$; all pure profiles & exhaustive \\
$S_\infty \subseteq E$ for all $E \in \mathcal{S}(AF)$
  & all $4{,}164$ AFs, $2 \leq n \leq 4$ & exhaustive \\
Prop~\ref{prop:ce-char} (deviation/characterisation identities)
  & $64$ AFs ($n{=}3$) $\times$ $40$ distributions; $n{=}5$ sample
  & $2{,}860$ \\
Prop~\ref{prop:stable-ce} (saturation $\Leftrightarrow$ stable support)
  & all $255$ supports $\times$ $64$ AFs ($n{=}3$); $n{=}5$ sample
  & $16{,}620$ \\
Lem~\ref{lem:product} (product CE $\Leftrightarrow$ Nash)
  & grid $\{0, \tfrac14, \tfrac12, \tfrac34, 1\}^3 \times 64$ AFs
  & $8{,}000$ \\
Prop~\ref{prop:jus} (mixtures over stables are JUS, and CE)
  & $n{=}3$; \emph{all} $4{,}096$ AFs at $n{=}4$; $n{=}5$ sample
  & $13{,}313$ \\
$\delta_{s_E} \in \PF_{\mathrm{JUS}}(AF) \Leftrightarrow E \in \mathcal{S}(AF)$
  & all AFs and all $E$, $n = 3, 4$ & $66{,}048$ \\
Prop~\ref{prop:labellings} (complete labellings vs Nash)
  & all complete labellings, all AFs, $n = 3, 4$ & $8{,}743$ \\
General payoffs $G^{a,b}_{stab}$ (bound $\tfrac{a}{a+b}$, threshold $\tfrac{b}{a+b}$)
  & $400$ AFs, random rational $a, b$ & $400$ \\
Thms~\ref{thm:grounded-ce}, \ref{thm:attack-law} (all vertices of $\CE$)
  & exact vertex enumeration, all $68$ AFs, $2 \leq n \leq 3$; both witnesses
  & $780$ vertices \\
Examples~\ref{ex:coh-fail} and~\ref{ex:opt-fail}; self-attack,
  & exact rational arithmetic & all \\
\quad quasi-strictness, and JUS-strictness instances & & \\
\bottomrule
\end{tabular}
\caption{Computational verification, all in exact rational
arithmetic, with no failures. ``Exhaustive'' means every
irreflexive AF in scope and every relevant profile was checked;
``sample'' entries additionally spot-check $n = 5$.}
\label{tab:verification}
\end{table*}

Statements that quantify over \emph{all} mixed or correlated
equilibria (Theorems~\ref{thm:grounded-in}, \ref{thm:grounded-ce}
and~\ref{thm:attack-law},
Theorem~\ref{thm:classification}(i)--(iii), and the
left-to-right directions involving arbitrary $\mu$) range over
continua and are established analytically; the verification
covers their underlying algebraic identities, all finite
instances, and every counterexample and equilibrium family
appearing in the paper. For Theorems~\ref{thm:grounded-ce}
and~\ref{thm:attack-law}, whose statements are linear in $\mu$,
enumerating the vertices of the polytope in exact arithmetic is
moreover a \emph{complete} check for each framework in scope. As noted in the Mixed Equilibria section, sampling-based
exploration is
structurally blind to mixed equilibria; exact arithmetic on
exhaustively enumerated objects avoids this pitfall.
\fi

\end{document}